\documentclass{article}
\usepackage{iclr2027_conference,times}

\usepackage{amsmath,amsfonts,bm}

\def\eqref#1{equation~\ref{#1}}

\def\1{\bm{1}}

\DeclareMathAlphabet{\mathsfit}{\encodingdefault}{\sfdefault}{m}{sl}
\SetMathAlphabet{\mathsfit}{bold}{\encodingdefault}{\sfdefault}{bx}{n}

\usepackage{amsmath,amssymb,mathtools}
\usepackage[table]{xcolor}
\usepackage{booktabs,multirow,tabularx,array}
\usepackage{graphicx}
\usepackage{float}
\usepackage{tikz}
\usetikzlibrary{arrows.meta,backgrounds,calc,fit,positioning,shapes.geometric}
\usepackage{enumitem}
\usepackage{microtype}
\usepackage{hyperref}
\usepackage{url}

\definecolor{ComateNavy}{HTML}{2C3259}
\definecolor{ComateBlue}{HTML}{4A527E}
\definecolor{ComateSky}{HTML}{ECEEF6}
\definecolor{ComateTeal}{HTML}{0F9E7D}
\definecolor{TitleTeal}{HTML}{007979}
\definecolor{ComateMint}{HTML}{E5F5F1}
\definecolor{ComateGold}{HTML}{DCB13C}
\definecolor{ComateYellow}{HTML}{FAF4DD}
\definecolor{ComateCoral}{HTML}{B98A17}
\definecolor{ComateRose}{HTML}{F8F0D4}
\definecolor{ComateInk}{HTML}{242842}
\definecolor{ComateGray}{HTML}{70758B}
\definecolor{ComateLight}{HTML}{F7F7FA}

\newcommand{\method}{\textsc{CoMATE}}

\newcolumntype{Y}{>{\centering\arraybackslash}X}
\newcolumntype{L}[1]{>{\raggedright\arraybackslash}p{#1}}
\newcolumntype{C}[1]{>{\centering\arraybackslash}p{#1}}

\newcommand{\tightdisplay}{%
  \setlength{\abovedisplayskip}{6pt plus 1pt minus 1pt}%
  \setlength{\belowdisplayskip}{6pt plus 1pt minus 1pt}%
  \setlength{\abovedisplayshortskip}{2pt plus 1pt}%
  \setlength{\belowdisplayshortskip}{4pt plus 1pt minus 1pt}}

\definecolor{LevelPassFill}{HTML}{E8F4EA}
\definecolor{LevelPartialFill}{HTML}{FFF4CC}
\definecolor{LevelFailFill}{HTML}{FBE8E8}
\definecolor{LevelPendingFill}{HTML}{F1F3F5}
\definecolor{ResultGainGreen}{HTML}{008A00}

\expandafter\def\csname comatefullscore@AR25\endcsname{32,50,75,37,89,159,233,73}
\expandafter\def\csname comatefullscore@BP35\endcsname{21,48,44,38,33,87,86,131,163}
\expandafter\def\csname comatefullscore@CD82\endcsname{55,8,41,21,23,23}
\expandafter\def\csname comatefullscore@CN04\endcsname{29,54,85,300,208,113}
\expandafter\def\csname comatefullscore@DC22\endcsname{59,102,67,98,324,578}
\expandafter\def\csname comatefullscore@FT09\endcsname{43,12,23,28,65,37}
\expandafter\def\csname comatefullscore@G50T\endcsname{78,175,179,230,96,54,67}
\expandafter\def\csname comatefullscore@KA59\endcsname{28,109,51,51,33,132,326}
\expandafter\def\csname comatefullscore@LF52\endcsname{32,81,60,71,205,148,244,109,164,225}
\expandafter\def\csname comatefullscore@LP85\endcsname{17,38,31,16,41,60,26,159}
\expandafter\def\csname comatefullscore@LS20\endcsname{22,123,73,84,96,192,186}
\expandafter\def\csname comatefullscore@M0R0\endcsname{30,111,203,26,500,237}
\expandafter\def\csname comatefullscore@R11L\endcsname{22,33,51,26,52,49}
\expandafter\def\csname comatefullscore@RE86\endcsname{26,42,86,108,189,139,424,241}
\expandafter\def\csname comatefullscore@S5I5\endcsname{20,89,106,54,162,38,86,83}
\expandafter\def\csname comatefullscore@SB26\endcsname{18,28,18,19,31,23,58,18}
\expandafter\def\csname comatefullscore@SC25\endcsname{36,6,32,83,143,50}
\expandafter\def\csname comatefullscore@SK48\endcsname{61,177,101,103,230,181,125,92}
\expandafter\def\csname comatefullscore@SP80\endcsname{39,58,25,148,96,152}
\expandafter\def\csname comatefullscore@SU15\endcsname{22,42,26,115,36,31,8,40,41}
\expandafter\def\csname comatefullscore@TN36\endcsname{32,72,26,40,30,55,62}
\expandafter\def\csname comatefullscore@TR87\endcsname{54,58,40,45,71,146}
\expandafter\def\csname comatefullscore@TU93\endcsname{19,16,34,42,123,80,14,23,111}
\expandafter\def\csname comatefullscore@VC33\endcsname{7,18,44,61,131,34,152}
\expandafter\def\csname comatefullscore@WA30\endcsname{71,119,183,98,368,68,79,442,415}

\newcommand{\scorepair}[2]{%
  \mbox{#1/\textcolor{ComateGray}{#2}}%
}
\newcommand{\scoregain}[1]{%
  \textcolor{ResultGainGreen}{\fontsize{6}{7}\selectfont\bfseries\,(#1)}%
}

\newcommand{\levelprogress}[2]{%
  \begingroup
  \ifcsname comatefullscore@#1\endcsname
    \edef\levelfullthresholds{\csname comatefullscore@#1\endcsname}%
  \else
    \PackageError{CoMATE}{Missing full-score thresholds for #1}%
      {Add the author-approved game thresholds before rendering this row.}%
  \fi
  \pgfmathsetlengthmacro{\levelslotwidth}{0.1*\linewidth}%
  \def\levelfailure{F}%
  \def\levelpadding{X}%
  \def\levelpending{?}%
  \begin{tikzpicture}[x=\levelslotwidth,y=1pt,baseline=4.5pt]
    \foreach \cellvalue [count=\cellindex from 0] in {#2} {
      \def\cellfill{LevelPassFill}
      \def\celllabel{\cellvalue}
      \ifx\cellvalue\levelfailure
        \def\cellfill{LevelFailFill}
      \else
      \ifx\cellvalue\levelpending
        \def\cellfill{LevelPendingFill}
        \def\celllabel{--}
      \else
      \ifx\cellvalue\levelpadding
        \def\cellfill{white}
        \def\celllabel{}
      \else
        \pgfmathtruncatemacro{\levelfullthreshold}{{\levelfullthresholds}[\cellindex]}
        \ifnum\cellvalue>\levelfullthreshold\relax
          \def\cellfill{LevelPartialFill}
        \fi
      \fi\fi\fi
      \path[fill=\cellfill] (\cellindex,0) rectangle ({\cellindex+1},13);
      \node[inner sep=0pt,text=ComateInk,
            font={\normalfont\fontsize{5.5}{7}\selectfont}]
        at ({\cellindex+0.5},6.5) {\celllabel};
    }
    \foreach \divider in {1,...,9}
      \draw[white,line width=0.4pt] (\divider,0) -- (\divider,13);
  \end{tikzpicture}%
  \endgroup
}

\hypersetup{
  colorlinks=true,
  linkcolor=black,
  citecolor=TitleTeal,
  urlcolor=ComateNavy,
  pdftitle={CoMATE: Consolidating Memory Across Trajectories for Long-Horizon Interactive Exploration},
  pdfauthor={Jinsong Li, Xiaoyi Dong, Dongdong Chen, Dahua Lin}
}

\title{
\includegraphics[width=0.2\textwidth]{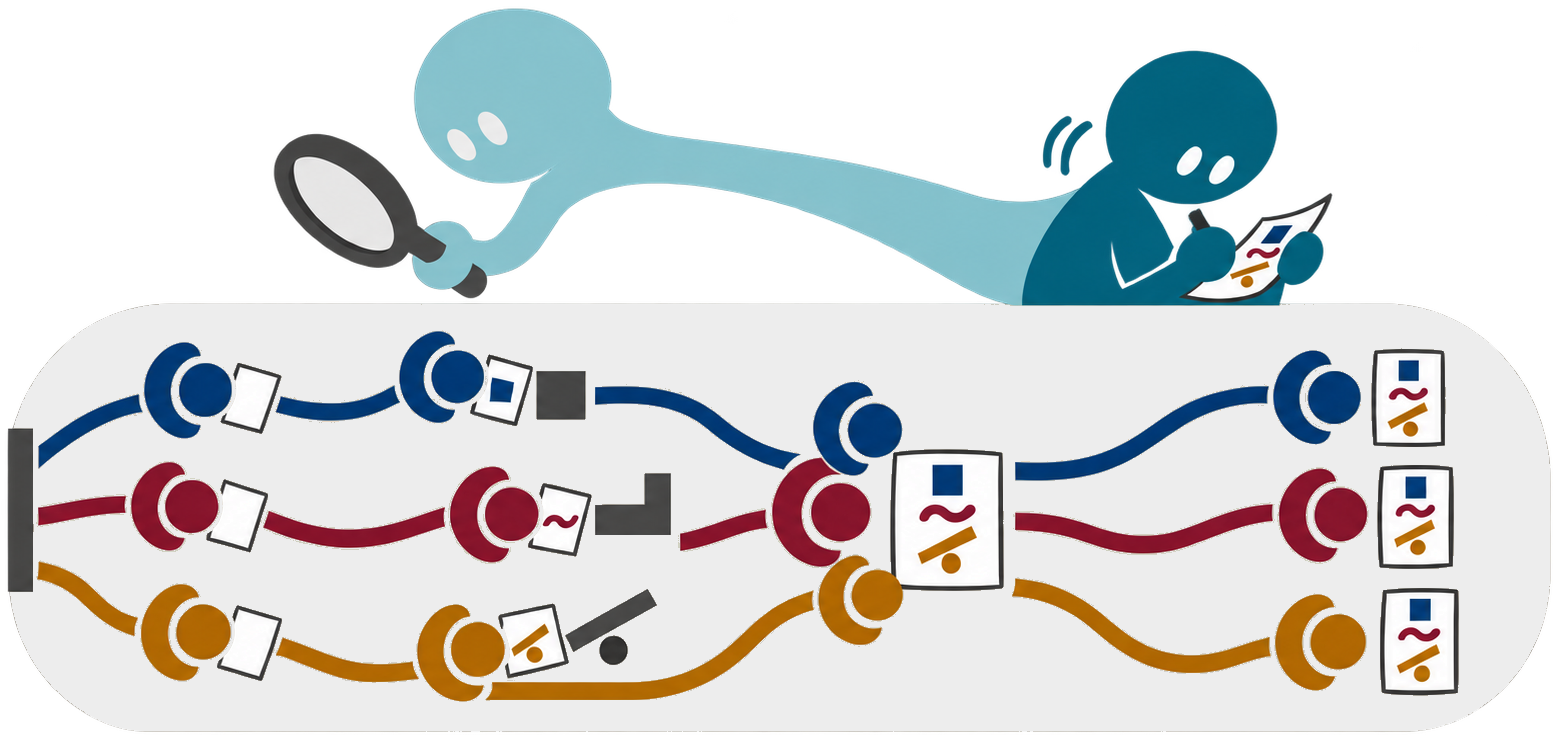} \textcolor{TitleTeal}{CoMATE:}
\textcolor{TitleTeal}{Co}nsolidating \textcolor{TitleTeal}{M}emory\\ \textcolor{TitleTeal}{A}cross \textcolor{TitleTeal}{T}rajectories for Long-Horizon\\
Interactive \textcolor{TitleTeal}{E}xploration}

\author{%
Jinsong Li{$^{1,2}$\thanks{This work was done during an internship at Microsoft. $^{\dagger}$Corresponding authors.}} ~
Xiaoyi Dong$^{2\dagger}$ ~ Dongdong Chen$^{2}$ ~ Dahua Lin$^{1\dagger}$ \\
\\
$^{1}$The Chinese University of Hong Kong \quad $^{2}$Microsoft \\
\\
{\hypersetup{urlcolor=TitleTeal}\small\bfseries\url{https://github.com/Li-Jinsong/CoMATE}}
}

\iclrfinalcopy

\ifdefined\pdfsuppressptexinfo\pdfsuppressptexinfo=-1\fi
\begin{document}

\maketitle

\begin{abstract}
As agents take on increasingly complex and demanding tasks, reliable long-horizon performance is becoming essential but remains difficult to achieve. This difficulty is evident in long-horizon interactive exploration, where ARC-AGI-3 remains very hard for frontier models in official direct-play evaluations. Parallel exploration at test time can improve performance by generating complementary experience, but shared notes alone do not establish which claims are supported, when they apply, or how conflicting accounts should be reconciled. We introduce \method{}, an evidence-grounded memory consolidation framework. A fresh-context model examines agents' written memories and observer-view trajectories, producing collective entries with supporting evidence, epistemic status, and applicability conditions. Agents query this knowledge during subsequent exploration. Because results on ARC-AGI-3 depend heavily on the agent harness, we compare memory treatments under a shared parallel search protocol. Level-wise branching, checkpoint handoff, and retries are common to all conditions, so the no-consolidation baseline also retains a full parallel group at each new level. Under this protocol, \method{} raises RHAE from 55.1 to 80.1 with six GPT-5.5 agents on the 25 public games, completing 22 games and 171 of 183 levels; nine agents reach 80.9 RHAE and 173 levels. With GPT-5.6 Sol, it raises RHAE from 87.6 to 97.0 and completes all 25 games and 183 levels. Action- and token-budget curves account for both gameplay and memory-related inference, while automated and human audits separately assess memory correctness and citation support. These results support cross-trajectory consolidation on ARC-AGI-3 and its potential for broader long-horizon interactive exploration.
\end{abstract}

\section{Introduction}
\label{sec:introduction}

\begin{figure}[t]
\centering
\includegraphics[width=\linewidth]{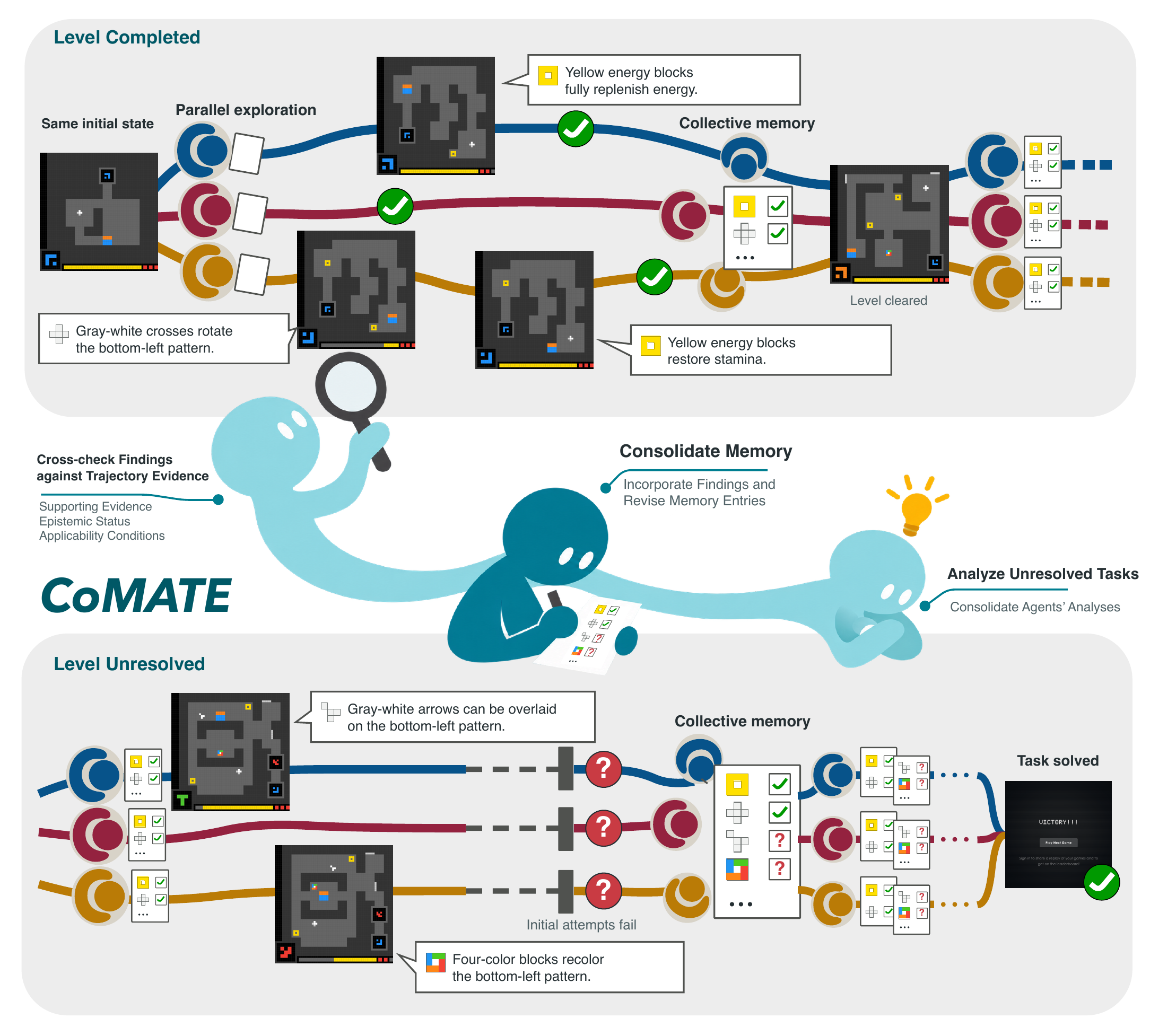}
\caption{\textbf{Overview of \method{}.}
The shared level-wise search scaffold starts agents from the same
checkpoint and hands a successful state forward to the next level.
Agents develop their own trajectories and individual memories.
\method{} adds memory consolidation, which cross-checks
their findings against recorded trajectory evidence and incorporates
complementary knowledge into collective memory, with supporting evidence
and epistemic status for each entry. Unresolved entries prioritize the
best-performing agent's interpretation while preserving uncertainty.
All agents can retrieve relevant entries. If all initial attempts end
without solving the level, the same process consolidates their analyses
into collective memory to guide every agent's further exploration.}
\label{fig:overview}
\end{figure}
\vspace{-6pt}

Agents are increasingly expected to carry out complex, demanding tasks
rather than provide isolated responses. Progress in foundation models
\citep{brown2020language,ouyang2022training,openai2023gpt4,touvron2023llama2,
google2024gemini15,dubey2024llama3,yang2024qwen2,deepseekai2024deepseekv3}
and their use in reasoning and tool-based interaction
\citep{yao2023react,schick2023toolformer,wang2023voyager,yang2024sweagent}
has expanded their applications. Reliable long-horizon performance
requires more than handling each step well: agents must preserve useful
experience, revise mistaken interpretations, and sustain progress across
interdependent actions. Earlier observations and assumptions shape later
decisions, complicating sustained progress.

The difficulty is especially apparent in long-horizon interactive
exploration, where an agent must understand an unfamiliar environment
while deciding how to act. Early observations may support competing
explanations, allowing mistaken assumptions to persist through many
actions. Extending an attempt can therefore prolong exploration under
the same incomplete understanding. ARC-AGI-3 remains very hard for
frontier models in official direct-play evaluations
\citep{arcprize2026arcagi3,arcprize2026leaderboard}. On the 25 public
games used in this paper, ARC Prize's own runs with its standard
single-agent harness score 0.73\% RHAE for GPT-5.5 at high reasoning
effort, completing 5 of 183 levels \citep{arcprize2026gpt55scorecard},
and 13.33\% for GPT-5.6 Sol at max effort, or about 5.2\% at high effort
\citep{arcprize2026gpt56sol} (Appendix~\ref{app:official-scores}).
Such results depend on the agent harness as well as the model.
We therefore study the additional value of memory consolidation
under an enhanced base harness and a parallel search protocol shared
across the main comparisons, so that the evaluation centers on memory
treatment rather than leaderboard standing.

Parallel exploration offers one response at test time.
By pursuing different plans and testing different hypotheses, agents can
generate diverse candidate solutions
\citep{wang2023selfconsistency,yao2023treeofthoughts,snell2024scaling}.
A level-wise search procedure can advance the whole group when one
agent succeeds, preserving parallel exploration at later levels.
Such a state handoff does not, however, reconcile what different agents
learned. Their records can contain complementary observations and
conflicting interpretations whose validity depends on different conditions.
In LS20's second level, the best-performing agent reaches the exit
without testing an energy block, leaving its replenishment mechanism
undiscovered. This omission leads to repeated unsuccessful attempts
in the third level before the agent rediscovers the mechanism.
Other agents had already observed the effect, and \method{} can
consolidate their evidence to guide subsequent exploration.
Passing a level validates progress, not the completeness of every
agent's understanding.

Experience-derived knowledge and evolving memory already support
agents, as illustrated by ExpeL and A-MEM
\citep{zhao2023expel,xu2025amem}. ReasoningBank, ACE, and G-Memory
accumulate memory across trajectories or agents, and the Symbolica harness
we build on shares self-labeled memory among agents
\citep{ouyang2026reasoningbank,zhang2026ace,zhang2025gmemory,symbolica2026arcgentica}.
In these methods, whether a claim counts as established is decided by its
writer, task outcomes, or usefulness signals rather than by checking it
against recorded observations (Appendix~\ref{app:related}).
The question here is not simply
whether agents should share information, but how evidence-grounded
consolidation can improve on making their notes jointly visible or
compressing them into an unstructured summary.
Agents may describe related observations differently, or reach apparently
conflicting conclusions under different conditions.
Their accounts need to be connected to the evidence
that supports them before the resulting knowledge can guide further
exploration. Memory must therefore distinguish observations from
interpretations and make clear which findings remain unresolved and
under what conditions they apply.
We introduce \method{} to meet this need through memory consolidation.
It cross-checks individual memories against recorded interactions to
fill gaps in agents' understanding. Collective entries retain evidence,
epistemic status, and applicability conditions for later use by all agents.
If initial exploration remains unresolved, the same process updates
collective memory to guide further attempts (Figure~\ref{fig:overview}).

Our contributions are threefold.
\begin{itemize}[leftmargin=1.35em,itemsep=2pt,topsep=3pt]
    \item We study cross-trajectory memory organization on ARC-AGI-3 under
    a shared level-wise search scaffold, distinguishing memory treatment
    from branching and state-handoff advantages.
    \item We introduce \method{}, which consolidates individual memories
    and trajectory evidence into revisable collective memory with explicit
    epistemic status and applicability conditions.
    \item Under the shared search protocol on all 25 public ARC-AGI-3 games and
    183 levels, \method{} raises RHAE from 55.1 to 80.1 with six GPT-5.5
    agents, completing 22 games and 171 levels. Nine agents reach 80.9 RHAE.
    With GPT-5.6 Sol, \method{} raises RHAE from 87.6 to 97.0,
    completing 25 games and 183 levels.
    Resource curves include memory-related LM calls, and direct memory
    audits complement the task-level results. These ARC-AGI-3 findings
    may inform broader long-horizon interactive exploration.
\end{itemize}

\section{Related Work}
\label{sec:related}

Interactive-agent research examines observation, reasoning, and tool
use over extended action sequences.
AgentBench, WebArena, SWE-bench, and OSWorld cover general agent
capabilities, web interaction, software engineering, and desktop use
\citep{liu2024agentbench,zhou2024webarena,
jimenez2024swebench,xie2024osworld}. ARC and ConceptARC examine
abstraction and generalization \citep{chollet2019measure,
moskvichev2023conceptarc}, while ARC-AGI-3 studies unfamiliar tasks
through interactive exploration \citep{arcprize2026arcagi3}.
Recent agent frameworks also examine this setting
\citep{symbolica2026arcagi3}. These benchmarks extend the study of
reasoning from isolated responses to sustained behavior in environments
where earlier observations influence later decisions.

Inference-time reasoning and memory provide complementary approaches
to organizing extended computation. Reasoning traces, candidate
sampling, and search have been studied as ways to improve problem
solving \citep{wei2022chain,wang2023selfconsistency,
yao2023treeofthoughts,snell2024scaling}, including through multi-agent
interaction \citep{wu2023autogen,du2023improving}. Work on agent memory
and reflection investigates how experiences, retrieved information,
and lessons from feedback can support subsequent decisions
\citep{park2023generativeagents,packer2023memgpt,
shinn2023reflexion}. ExpeL extracts reusable natural-language knowledge
from experience \citep{zhao2023expel}, while A-MEM studies dynamically
organized and evolving agent memory \citep{xu2025amem}. Recent research
further explores recursive context processing, continual agent
adaptation, and programmatic memory \citep{zhang2026rlm,karten2026continual,
primeintellect2026primeagent,fox2026prolong}. Other systems draw on
several trajectories or agents: ReasoningBank contrasts multiple
trajectories for the same query, ACE curates itemized context entries
from execution feedback, and G-Memory organizes multi-agent collaboration
experience \citep{ouyang2026reasoningbank,zhang2026ace,zhang2025gmemory}.
The harness we extend already shares one memory store among its agents
and asks each writer to separate confirmed findings from hypotheses
\citep{symbolica2026arcgentica}, a form of sharing that
Section~\ref{sec:memory-comparisons} evaluates directly. Across these methods, whether a stored
claim counts as established is settled by the model that writes it, by
task outcomes, or by usefulness signals. \method{} instead assigns this
decision to a separate consolidator that checks each claim against the
recorded observations. Appendix~\ref{app:related} details this comparison;
descriptions follow the cited papers, and the description of the
Symbolica harness follows its released code.

\section{CoMATE}
\label{sec:method}

\subsection{Overview and Formulation}
\label{sec:formulation}

\method{} augments a shared level-wise search scaffold with memory
consolidation (Figure~\ref{fig:overview}). At level \(l\), \(N\)
gameplay agents explore from a common entry checkpoint. A successful
state is handed forward, and the next level again receives \(N\)
branches. The no-consolidation baseline shares the branching,
handoff, and retry trigger; memory processing adds no gameplay branches.

\begin{figure}[t]
\centering
\includegraphics[width=\linewidth]{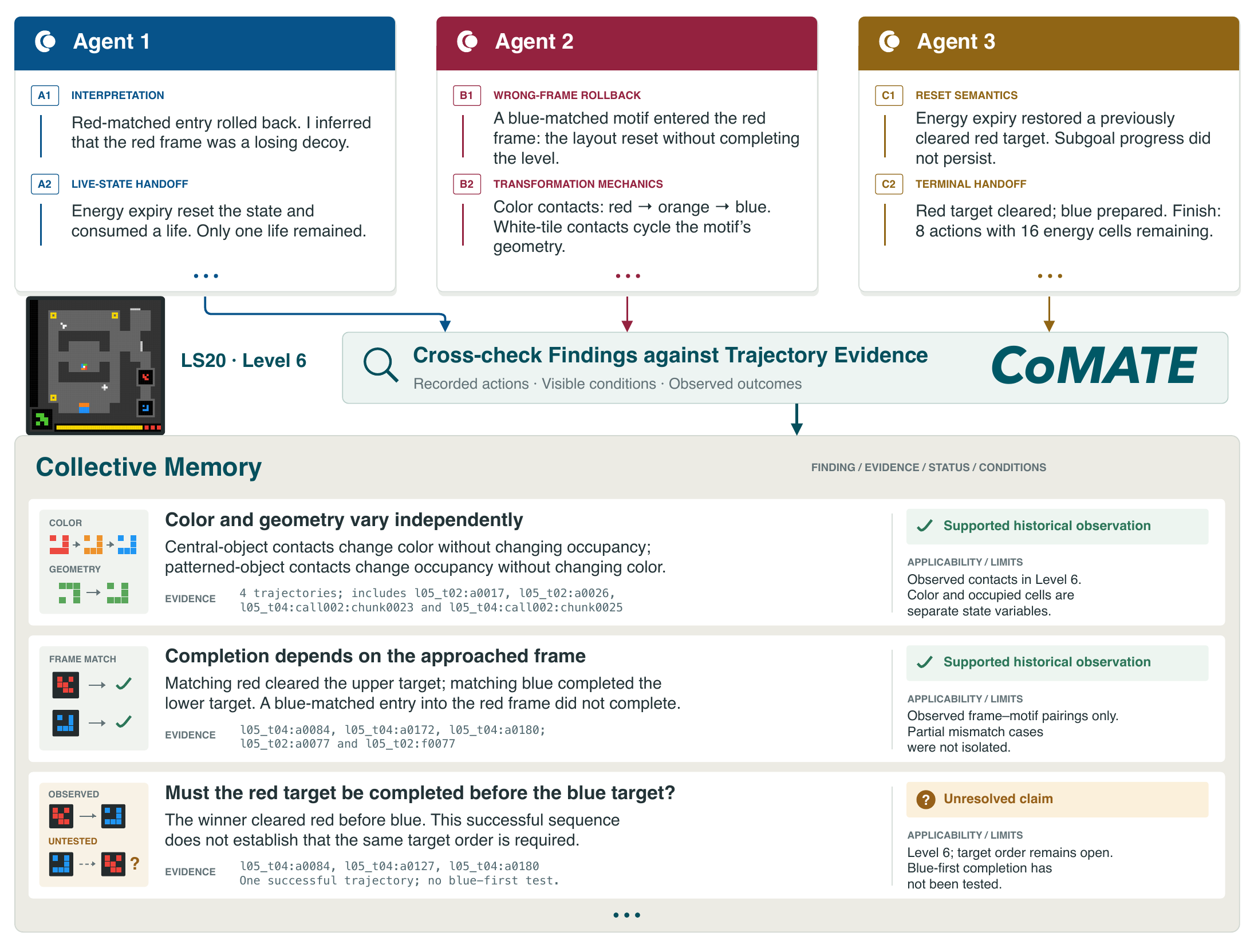}
\caption{\textbf{Memory organization and use in \method{}.}
Selected individual memories and collective entries from LS20's sixth
level connect complementary discoveries to trajectory evidence.
Entries record findings, supporting evidence, epistemic status, and
applicability conditions. A successful target order remains an
observation, not an established requirement.}
\label{fig:memory}
\end{figure}

Agents record findings and questions in individual memory during
exploration. Level completion triggers consolidation, anchored by
environment feedback.
For agent \(i\in\{1,\ldots,N\}\), let \(\tau_l^{(i)}\) be its recorded
observation--action trajectory and \(W_l^{(i)}\) its individual memory.
Consolidation updates the existing collective memory \(K_l\) using
these paired records:\tightdisplay
\begin{equation}
    \mathcal{B}_l=\{(\tau_l^{(i)},W_l^{(i)})\}_{i=1}^{N},
    \qquad K_l^{+}=\operatorname{Consolidate}(K_l,\mathcal{B}_l).
    \label{eq:epistemic}
\end{equation}
The superscript \(+\) denotes a revised memory version available to
all agents. The same operation also processes unresolved experience
before further attempts.

\subsection{Evidence-Grounded Cross-Trajectory Memory}
\label{sec:memory}

A separate, fresh-context instance of the gameplay backbone executes
consolidation. It receives the agents' notes and an observer-view
trajectory containing visible observations, actions, and feedback,
but excluding executed code and internal reasoning traces.
Long records are processed in segments to extract observations and
their evidence references, then aggregated and compared across agents.
The consolidator examines existing evidence without conducting new
environment tests.
Related claims are checked against recorded actions, conditions,
and outcomes, not agreement between generated accounts alone.
Consistent evidence can support a finding; conflicting evidence can
restrict its scope or leave it unresolved. Each memory entry is\tightdisplay
\begin{equation}
    e=(\phi,\mathcal{E},s,\sigma),
    \label{eq:memory-entry}
\end{equation}
where \(\phi\) is the finding, \(\mathcal{E}\) its supporting evidence,
\(s\) its epistemic status, and \(\sigma\) its applicability conditions.
These fields form one coupled representation rather than independent
annotations: \(\mathcal{E}\) comes from checking the claim against recorded
trajectories, \(s\) is assessed against \(\mathcal{E}\), and \(\sigma\)
records the scope within which \(\mathcal{E}\) supports \(\phi\).
Entries convey mechanisms and their limits, not prescribed action
sequences (Figure~\ref{fig:memory}).
For unresolved findings, the best-performing agent's interpretation
receives provisional priority but cannot override contradictory
trajectory evidence. Later observations can revise the entry as a whole
while earlier versions and supporting records remain available.

\subsection{Memory-Guided Exploration}
\label{sec:gating}

Collective memory has no fixed entry-count limit and is queried rather
than loaded in full. When a question remains after inspecting the
current observation and individual notes, an agent supplies an action
trigger, visible subject, and effect type. Structured and lexical
filtering select bounded candidates; a stateless, read-only LLM
retriever then collates relevant evidence, preserving conflicts and
uncertainty. No match produces an explicit failure. Retrieved material
describes historical findings rather than action plans, and the agent
judges its applicability against the current observation. Several
queries may precede an environment action.
If all initial attempts end without solving the level, the same
consolidation process extracts information from their unsuccessful
experience. The level then receives one further attempt from its
entry checkpoint, with updated collective memory and up to 1000 further actions
per agent. This uses prior evidence to guide continued exploration while
retaining the common branching and state-handoff mechanism.

\begin{table}[t]
\caption{\textbf{Main results on ARC-AGI-3.}
The six-agent no-consolidation baseline (B6) and \method{} share the
base harness and level-wise search protocol. Results are paired by
backbone. All conditions use 500 initial actions per agent per level;
a level all six agents fail receives one retry, with per-agent budgets
shown. \(\infty^{*}\) marks a retry run until the agent concedes, not an
unlimited inference budget.
}
\label{tab:main-results}
\centering
\renewcommand{\arraystretch}{1.26}
\setlength{\tabcolsep}{3pt}
\footnotesize
\begin{tabular*}{\textwidth}{@{\extracolsep{\fill}}llcccc@{}}
\toprule
\textbf{Model} & \textbf{Method} & \textbf{Retry budget} &
\textbf{Score} & \textbf{Levels} & \textbf{Clears} \\
\midrule
GPT-5.4 & B6 & \(\infty^{*}\) &
\scorepair{25.2}{36.4} & 71/183 (51) & 4/25 (2) \\
& \textcolor{ComateTeal}{\textbf{\method{}}} & 1000 &
\scorepair{33.3}{45.0} & 87/183 (69) & 5/25 (4) \\
\addlinespace[2pt]
GPT-5.5 & B6 & \(\infty^{*}\) &
\scorepair{55.1}{67.5} & 142/183 (92) & 13/25 (6) \\
& \textcolor{ComateTeal}{\textbf{\method{}}} & 1000 &
\scorepair{80.1}{85.9} & 171/183 (132) & 22/25 (12) \\
\addlinespace[2pt]
GPT-5.6 Sol & B6 & \(\infty^{*}\) &
\scorepair{87.6}{88.7} &
177/183 (132) &
23/25 (14) \\
& \textcolor{ComateTeal}{\textbf{\method{}}} & 1000 &
\scorepair{97.0}{97.7} &
183/183 (164) &
25/25 (23) \\
\bottomrule
\end{tabular*}
\end{table}

\begin{table}[t]
\newcommand{\perlevelrows}{%
LP85 & 8 & \underline{8/8} & \levelprogress{LP85}{7,11,17,25,18,49,9,53,X,X} & \scorepair{\underline{100.0}}{95.5} & \underline{8/8} & \levelprogress{LP85}{8,13,20,13,11,20,5,27,X,X} & \scorepair{\underline{100.0}}{\underline{100.0}} \\
SB26 & 8 & \underline{8/8} & \levelprogress{SB26}{9,15,15,15,17,19,17,17,X,X} & \scorepair{\underline{100.0}}{\underline{100.0}} & \underline{8/8} & \levelprogress{SB26}{9,24,15,15,17,19,17,17,X,X} & \scorepair{\underline{100.0}}{\underline{100.0}} \\
SU15 & 9 & \underline{9/9} & \levelprogress{SU15}{11,77,19,17,70,22,11,44,197,X} & \scorepair{63.8}{76.7} & \underline{9/9} & \levelprogress{SU15}{11,26,21,18,64,10,7,28,32,X} & \scorepair{\underline{100.0}}{\underline{95.1}} \\
TU93 & 9 & \underline{9/9} & \levelprogress{TU93}{23,16,19,33,42,28,18,21,108,X} & \scorepair{\underline{100.0}}{95.6} & \underline{9/9} & \levelprogress{TU93}{18,14,19,18,38,43,15,23,59,X} & \scorepair{\underline{100.0}}{\underline{99.3}} \\
\addlinespace[2pt]
AR25 & 8 & \underline{8/8} & \levelprogress{AR25}{15,22,64,22,29,62,42,47,X,X} & \scorepair{\underline{100.0}}{\underline{100.0}} & \underline{8/8} & \levelprogress{AR25}{17,15,50,23,32,64,125,75,X,X} & \scorepair{\underline{100.0}}{99.7} \\
KA59 & 7 & \underline{7/7} & \levelprogress{KA59}{14,50,52,59,42,250,319,X,X,X} & \scorepair{76.4}{88.0} & \underline{7/7} & \levelprogress{KA59}{15,55,42,51,27,71,179,X,X,X} & \scorepair{\underline{100.0}}{\underline{100.0}} \\
CN04 & 6 & \underline{6/6} & \levelprogress{CN04}{18,50,67,39,88,57,X,X,X,X} & \scorepair{\underline{100.0}}{\underline{100.0}} & \underline{6/6} & \levelprogress{CN04}{18,33,30,41,51,61,X,X,X,X} & \scorepair{\underline{100.0}}{\underline{100.0}} \\
FT09 & 6 & \underline{6/6} & \levelprogress{FT09}{7,7,14,27,62,21,X,X,X,X} & \scorepair{\underline{100.0}}{\underline{100.0}} & \underline{6/6} & \levelprogress{FT09}{4,7,14,16,21,13,X,X,X,X} & \scorepair{\underline{100.0}}{\underline{100.0}} \\
M0R0 & 6 & 5/6 & \levelprogress{M0R0}{25,43,87,32,74,F,X,X,X,X} & \scorepair{71.4}{80.2} & \underline{6/6} & \levelprogress{M0R0}{25,33,95,15,51,51,X,X,X,X} & \scorepair{\underline{100.0}}{\underline{100.0}} \\
\addlinespace[2pt]
SP80 & 6 & 4/6 & \levelprogress{SP80}{12,41,27,47,F,F,X,X,X,X} & \scorepair{47.6}{65.4} & \underline{6/6} & \levelprogress{SP80}{20,35,20,35,89,80,X,X,X,X} & \scorepair{\underline{100.0}}{\underline{100.0}} \\
TR87 & 6 & \underline{6/6} & \levelprogress{TR87}{35,80,28,93,317,166,X,X,X,X} & \scorepair{54.7}{71.9} & \underline{6/6} & \levelprogress{TR87}{29,33,32,21,30,24,X,X,X,X} & \scorepair{\underline{100.0}}{\underline{100.0}} \\
CD82 & 6 & \underline{6/6} & \levelprogress{CD82}{15,28,64,26,31,37,X,X,X,X} & \scorepair{48.7}{68.3} & \underline{6/6} & \levelprogress{CD82}{15,15,32,14,13,16,X,X,X,X} & \scorepair{\underline{100.0}}{\underline{92.2}} \\
RE86 & 8 & 6/8 & \levelprogress{RE86}{25,36,54,78,139,161,F,F,X,X} & \scorepair{58.3}{73.3} & \underline{8/8} & \levelprogress{RE86}{28,36,49,58,63,67,197,396,X,X} & \scorepair{\underline{96.9}}{\underline{94.2}} \\
VC33 & 7 & 4/7 & \levelprogress{VC33}{10,13,28,340,F,F,F,X,X,X} & \scorepair{22.7}{41.1} & \underline{7/7} & \levelprogress{VC33}{7,12,28,29,58,70,49,X,X,X} & \scorepair{\underline{94.9}}{\underline{92.7}} \\
\addlinespace[2pt]
SC25 & 6 & \underline{6/6} & \levelprogress{SC25}{23,5,20,132,312,109,X,X,X,X} & \scorepair{51.4}{75.8} & \underline{6/6} & \levelprogress{SC25}{19,5,29,116,162,39,X,X,X,X} & \scorepair{\underline{94.0}}{\underline{93.3}} \\
TN36 & 7 & \underline{7/7} & \levelprogress{TN36}{9,13,27,113,20,65,61,X,X,X} & \scorepair{85.8}{88.0} & \underline{7/7} & \levelprogress{TN36}{14,15,10,28,37,36,97,X,X,X} & \scorepair{\underline{87.7}}{\underline{92.1}} \\
DC22 & 6 & 4/6 & \levelprogress{DC22}{32,47,48,155,F,F,X,X,X,X} & \scorepair{40.5}{60.5} & \underline{6/6} & \levelprogress{DC22}{38,45,59,67,634,698,X,X,X,X} & \scorepair{\underline{80.6}}{\underline{89.0}} \\
WA30 & 9 & 7/9 & \levelprogress{WA30}{44,154,80,340,523,381,46,F,F,X} & \scorepair{37.4}{54.9} & \underline{9/9} & \levelprogress{WA30}{40,370,88,66,482,112,60,505,1034,X} & \scorepair{\underline{67.0}}{\underline{77.4}} \\
G50T & 7 & \underline{7/7} & \levelprogress{G50T}{47,47,70,63,164,238,204,X,X,X} & \scorepair{51.0}{73.4} & \underline{7/7} & \levelprogress{G50T}{44,82,132,67,69,161,895,X,X,X} & \scorepair{\underline{64.2}}{\underline{77.3}} \\
\addlinespace[2pt]
SK48 & 8 & 3/8 & \levelprogress{SK48}{21,309,52,F,F,F,F,F,X,X} & \scorepair{14.6}{32.2} & \underline{8/8} & \levelprogress{SK48}{23,61,89,206,450,264,115,615,X,X} & \scorepair{\underline{56.3}}{\underline{73.1}} \\
R11L & 6 & 1/6 & \levelprogress{R11L}{6,F,F,F,F,F,X,X,X,X} & \scorepair{4.8}{16.7} & \underline{6/6} & \levelprogress{R11L}{6,29,20,31,84,325,X,X,X,X} & \scorepair{\underline{56.0}}{\underline{76.8}} \\
LF52 & 10 & 4/10 & \levelprogress{LF52}{11,40,82,72,F,F,F,F,F,F} & \scorepair{16.3}{37.2} & \underline{6/10} & \levelprogress{LF52}{11,45,55,66,168,187,F,F,F,F} & \scorepair{\underline{38.2}}{\underline{57.9}} \\
LS20 & 7 & 4/7 & \levelprogress{LS20}{17,117,175,390,F,F,F,X,X,X} & \scorepair{14.5}{37.6} & \underline{7/7} & \levelprogress{LS20}{17,101,105,105,412,488,398,X,X,X} & \scorepair{\underline{36.4}}{\underline{65.6}} \\
S5I5 & 8 & 2/8 & \levelprogress{S5I5}{18,100,F,F,F,F,F,F,X,X} & \scorepair{7.6}{23.6} & \underline{3/8} & \levelprogress{S5I5}{18,44,82,F,F,F,F,F,X,X} & \scorepair{\underline{16.7}}{\underline{37.5}} \\
BP35 & 9 & 5/9 & \levelprogress{BP35}{22,48,77,228,304,F,F,F,F,X} & \scorepair{9.0}{31.1} & \underline{6/9} & \levelprogress{BP35}{37,61,92,207,37,537,F,F,F,X} & \scorepair{\underline{14.5}}{\underline{34.1}} \\
}

\caption{\textbf{Detailed GPT-5.5 results on ARC-AGI-3.}
B6 and \method{} use six agents with the same level-wise branching,
checkpoint handoff, and retry trigger. B6 omits cross-trajectory
memory consolidation while retaining the same level-wise search structure.
\#L denotes the number of levels in each game.
\colorbox{LevelPassFill}{Green} cells indicate completed levels with
\(\mathrm{RHAE}\geq100\), and \colorbox{LevelPartialFill}{Yellow} cells
indicate completed levels below that threshold; both show action counts.
\colorbox{LevelFailFill}{\texttt{F}} marks an unfinished level.
Score lists RHAE/LAE. Within each game, the best Solved and score
values are \underline{underlined}.}
\label{tab:per-level}
\centering
\renewcommand{\arraystretch}{1.12}
\setlength{\tabcolsep}{1pt}
\scriptsize
\begin{tabularx}{\textwidth}{L{0.65cm}C{0.38cm}C{0.86cm}YC{1.2cm}C{0.86cm}YC{1.2cm}}
\toprule
\multirow{2}{*}{\textbf{Game}} & \multirow{2}{*}{\textbf{\#L}} &
\multicolumn{3}{c}{\textbf{B6}} &
\multicolumn{3}{c}{\textbf{\method{}}} \\
\cmidrule(lr){3-5}\cmidrule(lr){6-8}
& & \textbf{Solved} & \textbf{Level actions} &
\textbf{Score} &
\textbf{Solved} & \textbf{Level actions} &
\textbf{Score} \\
\midrule
\perlevelrows
\midrule
\textbf{All} & 183 &
\textbf{142/183} & \textbf{13/25 clears} & \scorepair{\textbf{55.1}}{\textbf{67.5}} &
\textbf{171/183}\rlap{\scoregain{+29}} &
\multicolumn{2}{r}{\textbf{22/25 clears}\scoregain{+9}\hspace{1.5em}%
\scorepair{\textbf{80.1}\scoregain{+25.0}}{\textbf{85.9}\scoregain{+18.4}}} \\
\bottomrule
\end{tabularx}
\end{table}
\vspace{-6pt}

\section{Experiments}
\label{sec:experiments}

\subsection{Experimental Setup}
\label{sec:setup}

We evaluate \method{} on the 25 games and 183 levels of ARC-AGI-3's
Public Demonstration Set \citep{arcprize2026arcagi3}. The benchmark
report presents this set as a community-facing entry point that does not
cover every mechanic of the private set, which is designed to test
generalization rigorously. We developed \method{} blind to individual games: all 25
games use the same game-agnostic method, prompts, and protocol, with no
per-game adjustment and no game-specific heuristics or mechanism rules.
Development and evaluation used no game source code, recorded replays,
or outside information: agents and harness code reach each game only
through its environment interface, without web access or artifacts from
previous runs, and every run starts from empty memory. Since B6 and
\method{} share each backbone, any pretraining exposure to these games
affects both alike.
Gameplay runs with GPT-5.4,
GPT-5.5, and GPT-5.6 Sol all use \texttt{high} reasoning effort.
The shared base harness extends Symbolica's framework
\citep{symbolica2026arcagi3,symbolica2026arcgentica} with multimodal visual processing,
basic memory access, and historical-state queries. It preserves visible
frames for later inspection and controls action execution at level,
terminal-state, and budget boundaries. These facilities and gameplay
context handling are held fixed across memory conditions.

Main comparisons use six agents, and every condition gives each agent
500 initial actions per level. A level that all six agents fail receives
one retry from its entry checkpoint, under the same concession rule in
every condition. B6 retries afresh, without shared memory, and continues until
each agent concedes, sometimes using thousands of actions (\(\infty^{*}\));
\method{} and the sharing controls retry with their shared memory and
at most 1000 actions per agent beyond the initial 500. This cap is the
only budget difference,
so B6's retry is never more constrained than \method{}'s. These are
environment-action allowances, not inference budgets; only the width
study varies \(N\).

\subsection{Evaluation Metrics}
\label{sec:metrics}

We report Relative Human Action Efficiency (RHAE), the action-efficiency
metric defined by ARC-AGI-3, alongside Linear Action Efficiency (LAE).
Both score each completed level by the actions of the agent that completes
it; for a level completed on retry, this count also includes that agent's
unsuccessful initial attempt. LAE assigns a completed level
\(\min(100h/a,100)\), where \(h\) is the reference action count and \(a\)
this action count; unfinished levels receive zero.
LAE averages levels equally within each game, then games equally.
Score lists RHAE/LAE, with gray LAE.
All scores are computed on the public games under our parallel protocol
and serve as a controlled comparison of memory treatments, not as
official benchmark performance.
Official scoring counts the actions taken on first exposure to each game
\citep{arcprize2026arcagi3}, and competition mode allows only one
\texttt{make} call per game and a single scorecard for the whole run
\citep{arcprize2026competitionmode}. Our protocol instead runs parallel
agents with checkpoint handoff and retries. Actions of the other agents
do not enter RHAE or LAE, although their tokens are included in the
resource accounting below.

Levels and Clears report completed levels and fully completed games
as completed/total. Parentheses count full-score solutions
(\(\mathrm{RHAE}\geq100\)). \(\Delta\) Levels and
\(\Delta\) Final Score include cleared blockers and subsequent progress
through the end of continuation, with the latter using game-level aggregation.
We report actions and total input-plus-output tokens, not monetary cost.
Game-solving tokens include gameplay, failed attempts, consolidation,
trajectory analysis, and retrieval.

\subsection{Main Results}
\label{sec:main-results}

B6 is our six-agent no-consolidation baseline. It retains \method{}'s
level-wise search scaffold and base memory facilities.
Table~\ref{tab:main-results} pairs backbones;
Table~\ref{tab:per-level} details the GPT-5.5 results.
\method{} improves coverage and solution quality.
With GPT-5.5, it reaches 80.1 RHAE and 85.9 LAE, compared with
55.1 and 67.5 for the baseline. Completion rises from 142 to 171 levels
and from 13 to 22 full game clears, while levels reaching
\(\mathrm{RHAE}\geq100\) increase from 92 to 132.
GPT-5.4 also improves from 25.2 to 33.3 RHAE.
GPT-5.6 Sol's B6 score is 87.6 RHAE;
\method{} reaches 97.0 RHAE and 97.7 LAE,
with 25 game clears and 183 completed levels.
The GPT-5.5 comparison is stable across runs: B6 and \method{} were each
run five times, reporting the median-RHAE run, and their ranges (maximum
minus minimum) are at most 5 levels and under 3 RHAE for \method{}, whose
clears never vary, and 6 levels, under 5 RHAE, and 2 clears for B6. Every
\method{} run therefore exceeds every B6 run in RHAE, levels, and clears.

Coverage gains include R11L, from one of six levels to all six,
and SK48, from three of eight to all eight. Both methods clear CD82
and solve its first level in 15 actions, before consolidation has produced
any collective memory; \method{} then uses fewer actions at every later
level. Consolidation supports
progress and efficient solutions under the same search topology.

\subsection{From Memory Sharing to Consolidation}
\label{sec:memory-comparisons}

\begin{table}[t]
\caption{\textbf{Memory conditions under the same search protocol.}
All rows use GPT-5.5, six agents, the same enhanced harness, and the
budget and retry schedule of Section~\ref{sec:setup}. Apart from B6's
uncapped retry, the rows differ only in how agents' findings are passed
between agents.}
\label{tab:memory-sharing}
\centering
\renewcommand{\arraystretch}{1.22}
\setlength{\tabcolsep}{3pt}
\small
\begin{tabular*}{\textwidth}{@{\extracolsep{\fill}}lcccc@{}}
\toprule
\textbf{Cross-agent memory} & \textbf{Retry budget} &
\textbf{Score} & \textbf{Levels} & \textbf{Clears} \\
\midrule
None (B6) & \(\infty^{*}\) &
\scorepair{55.1}{67.5} & 142/183 (92) & 13/25 (6) \\
Individual memory & 1000 &
\scorepair{51.0}{63.4} &
145/183 (77) &
13/25 (6) \\
Plain summary & 1000 &
\scorepair{64.6}{71.4} &
157/183 (101) &
17/25 (7) \\
Unstructured entries & 1000 &
\scorepair{72.8}{81.1} &
164/183 (112) &
19/25 (9) \\
\textcolor{ComateTeal}{\textbf{\method{}}} & 1000 &
\scorepair{80.1}{85.9} & 171/183 (132) & 22/25 (12) \\
\bottomrule
\end{tabular*}
\end{table}

\begin{table}[t]
\caption{\textbf{System-level ablations of \method{}.}
All conditions use six agents under the same level-wise protocol. Bare6
plays directly without an agent framework, as in official evaluations; Symbolica6
uses Symbolica's original framework; B6 adds our harness extensions but
omits consolidation. \method{} w/o U omits unresolved-level
consolidation and further exploration, so it has no retry (--).
Retry budget is per agent; all conditions use 500 initial actions.
Hard-12 comprises all twelve
GPT-5.5 B6-uncleared games (90 levels).}
\label{tab:system-ablation}
\centering
\renewcommand{\arraystretch}{1.22}
\setlength{\tabcolsep}{2pt}
\footnotesize
\begin{tabularx}{\textwidth}{X C{1.1cm}C{1.55cm}C{1.95cm}C{1.45cm}
  C{1.55cm}C{1.65cm}C{1.35cm}}
\toprule
\multirow{2}{*}{\textbf{Configuration}} &
\textbf{Retry} &
\multicolumn{3}{c}{\textbf{All games}} &
\multicolumn{3}{c}{\textbf{Hard-12}} \\
\cmidrule(lr){3-5}\cmidrule(lr){6-8}
& \textbf{budget} & \textbf{Score} & \textbf{Levels} & \textbf{Clears} &
\textbf{Score} & \textbf{Levels} & \textbf{Clears} \\
\midrule
Bare6 & \(\infty^{*}\) &
\scorepair{1.3}{5.8} & 13/183 (6) & 0/25 (0) &
\scorepair{1.1}{5.2} & 6/90 (2) & 0/12 (0) \\
Symbolica6 & \(\infty^{*}\) &
\scorepair{46.5}{60.4} & 131/183 (75) & 11/25 (4) &
\scorepair{21.5}{39.0} & 42/90 (22) & 0/12 (0) \\
B6 & \(\infty^{*}\) &
\scorepair{55.1}{67.5} & 142/183 (92) & 13/25 (6) &
\scorepair{28.7}{46.2} & 49/90 (29) & 0/12 (0) \\
\method{} w/o U & -- &
\scorepair{78.1}{84.2} & 164/183 (132) & 18/25 (12) &
\scorepair{58.9}{71.5} & 72/90 (49) & 6/12 (2) \\
\textcolor{ComateTeal}{\textbf{\method{}}} & 1000 &
\scorepair{80.1}{85.9} & 171/183 (132) & 22/25 (12) &
\scorepair{63.1}{74.9} & 78/90 (49) & 9/12 (2) \\
\bottomrule
\end{tabularx}
\end{table}

Table~\ref{tab:memory-sharing} compares \method{} with four simpler ways
of passing on what agents learn. From top to bottom, each row adds one
part of \method{}, with the backbone, agents, harness, budgets
(Section~\ref{sec:setup}), and memory update points fixed. In \textbf{None (B6)}, each agent keeps its own memory,
as in the base framework, and cannot see the others'.
\textbf{Individual memory} shows each agent's native memory, including
the CONFIRMED and HYPOTHESIS labels its writer assigned, unchanged to the
other five, loaded in full into their context; it extends the base
harness's self-labeled sharing across agents.
\textbf{Plain summary} gives a fresh-context instance of the backbone the
same inputs as \method{}'s consolidator, the agents' notes and
observer-view trajectories, and passes its single paragraph in full to
every agent.
\textbf{Unstructured entries} matches \method{} in inputs, entry-level
storage, and retriever, but its consolidator merges findings into short
free-form entries without checking them against the trajectories or
recording evidence, epistemic status, and applicability conditions.

Sharing self-labeled memory brings no gain: individual memory reaches 51.0 RHAE,
against 55.1 for B6, possibly because unverified claims mislead other
agents or because loading every raw entry crowds their context. Each
further part of \method{} then adds to performance. Rewriting the
memories into one summary raises RHAE to 64.6. Storing separate entries
that agents retrieve on demand adds 8.2 points (72.8), keeping detail that
a single compressed paragraph loses. Checking claims against the
trajectories and recording evidence, epistemic status, and applicability
conditions adds another 7.3, reaching 80.1. Over five runs of
unstructured entries (median-RHAE run reported), RHAE varies by 1.4 and
completed levels by at most one from 164, so every \method{} run exceeds
every unstructured-entry run in both RHAE and levels.
This last step distinguishes \method{} from existing memory systems,
which already store and retrieve separate entries; its gain over a variant
already far stronger than the plain summary shows that making each
claim's support and scope explicit helps beyond entry-level memory.
Trajectory checking and the three fields enter together because they form
one dependency chain (Section~\ref{sec:memory}): checking yields the
evidence, the status is assessed against it, and the conditions record
where it holds. Removing any link leaves the others undefined (a status
with no evidence to assess, for instance), so per-field deletions would
not yield a coherent method; the unstructured-entries control instead
removes the whole chain with inputs, storage, and retrieval fixed,
testing the evidence-grounded design as a unit.

\subsection{System-Level Ablations}
\label{sec:ablations}

Table~\ref{tab:system-ablation} separates the harness from memory
consolidation. Under the same six-agent protocol, direct play without an
agent framework (Bare6) reaches 1.3 RHAE and Symbolica's original framework
(Symbolica6) 46.5; our harness extensions raise this to 55.1 (B6), the
enhanced baseline against which \method{} is compared. Points above this
baseline are harder to earn: beyond every level B6 completes, \method{}
completes 29 more that lie late in their games (79\% of the way through on
average, versus 50\%), have 2.4 times longer human baselines (179 versus
73 actions), and, as RHAE weights later levels more, carry 22.5 of the 100
attainable points.
Consolidating during progress alone gives \method{} w/o U
78.1 RHAE. Handling unresolved levels raises this to 80.1, adding
seven levels and four game clears. The same consolidation process thus
supports both accumulated knowledge reuse and recovery from blocked search.
Hard-12 contains all twelve GPT-5.5 B6-uncleared games (90 levels).
Here \method{} reaches 63.1 RHAE versus
28.7 for B6, completing 78 versus 49 levels and clearing nine games
versus none. The benefit therefore reaches the complete set of games
left unfinished by the baseline.

\subsection{Further Exploration on Blocked Levels}
\label{sec:continuation-analysis}

\begin{table}[t]
\caption{\textbf{Immediate and downstream benefits of further exploration.}
The cohort contains all seven games left blocked by the initial
GPT-5.5 \method{} pass, with six agents per case.
Continuation extends the existing attempts and Direct retry starts
fresh, both running until agents concede; \method{} uses collective
memory from the preceding experience and at most 1000 further actions per
agent. The gains
\(\Delta\) Levels and \(\Delta\) Final Score are measured through the
end of continuation, including cleared blockers and the later levels
they unlock.}
\label{tab:recovery}
\centering
\renewcommand{\arraystretch}{1.24}
\setlength{\tabcolsep}{2pt}
\small
\begin{tabular*}{\textwidth}{@{\extracolsep{\fill}}lcccc@{}}
\toprule
\textbf{Method} & \textbf{Blocked levels cleared} &
\textbf{Successful agents} &
\(\Delta\) \textbf{Levels} & \(\Delta\) \textbf{Final Score} \\
\midrule
Continuation & 0/7 & 0/42 & +0 & \scorepair{+0.0}{+0.0} \\
Direct retry & 1/7 & 3/42 & +2 & \scorepair{+0.7}{+0.6} \\
\textcolor{ComateTeal}{\textbf{\method{}}} & 5/7 & 18/42 & +7 &
\scorepair{+2.0}{+1.7} \\
\bottomrule
\end{tabular*}
\end{table}
\begin{table}[t]
\caption{\textbf{Effect of parallel exploration width in \method{}.}
All use GPT-5.5 and 500 initial actions per agent per level.
Mean actions averages the scored action counts over completed levels.}
\label{tab:width}
\centering
\renewcommand{\arraystretch}{1.27}
\setlength{\tabcolsep}{3pt}
\small
\begin{tabular*}{\textwidth}{@{\extracolsep{\fill}}ccccc@{}}
\toprule
\(\boldsymbol{N}\) & \textbf{Score} & \textbf{Levels} &
\textbf{Clears} & \textbf{Mean actions} \\
\midrule
3 & \scorepair{65.6}{72.1} & 140/183 (113) & 15/25 (10) & 116.2 \\
\textcolor{ComateTeal}{\textbf{6}} &
\scorepair{80.1}{85.9} & 171/183 (132) & 22/25 (12) & 92.3 \\
9 & \scorepair{80.9}{86.6} & 173/183 (136) & 22/25 (12) & 92.6 \\
\bottomrule
\end{tabular*}
\end{table}

The initial GPT-5.5 \method{} pass clears 18/25 games. We include the
first level left unresolved by all six agents in each of the remaining
seven games: all eligible cases, not a subset chosen by outcome or logs.
Table~\ref{tab:recovery} compares continuing existing attempts, fresh
retries without new consolidation, and fresh attempts using updated
collective memory. Continuation and Direct retry run until each agent
concedes, whereas \method{} caps further attempts at 1000 actions per
agent; gains are measured through the end of continuation.
Continuation resolves no blocker, Direct retry one, and
\method{} five, with 18 successful agents out of 42.
Those five blockers unlock two later levels, yielding seven new completions,
2.0/1.7 RHAE/LAE points, and a final 22/25 game clears.
The value of consolidation thus extends beyond the immediate obstacle
by restoring access to the rest of the game.

\subsection{Parallel Exploration Width}
\label{sec:width-analysis}

Table~\ref{tab:width} varies \(N\in\{3,6,9\}\) with GPT-5.5 and
500 initial actions per agent per level. Six agents capture most
of the gain: nine add only 0.8 RHAE and two levels, with no further
game clears. The six-agent configuration also shortens completed
solutions on average; the slight increase at nine reflects longer
solutions for its additional completions.

\subsection{Interaction and Token Efficiency}
\label{sec:resource-efficiency}

\vspace{-6pt}
\begin{figure}[t]
\centering
\includegraphics[width=\linewidth]{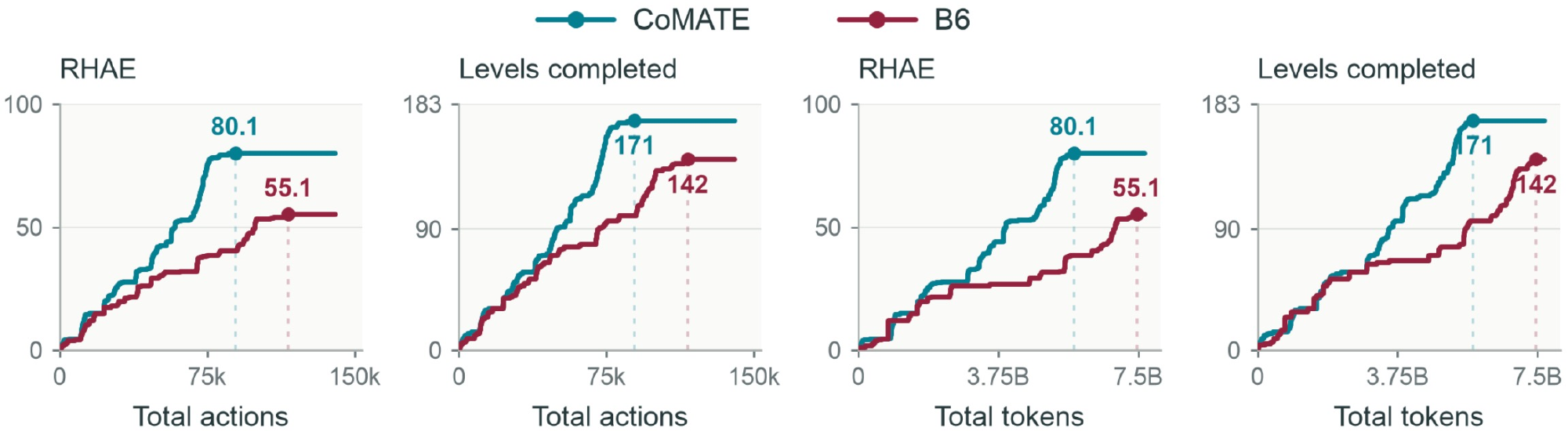}
\caption{\textbf{Performance versus environment-action and token budgets.}
GPT-5.5 results with six agents on all 25 games.
The left two panels plot RHAE and completed levels against environment
actions, and the right two against input-plus-output tokens.
Tokens include all gameplay and memory-related calls, including failures.
Markers denote first attainment of final scores; plateaus retain
achieved performance.}
\label{fig:budget-efficiency}
\end{figure}

At nearly every action or token budget, with tokens including
memory-related model calls, \method{}'s curves lie above B6's in both RHAE
and completed levels (Figure~\ref{fig:budget-efficiency}), a comparison
independent of where each condition's retry allowance ends its run. The
benefit therefore persists with consolidation and retrieval counted, not
only under an environment-action budget.

\subsection{Memory Reliability}
\label{sec:memory-reliability}

\begin{table}[t]
\caption{\textbf{Evidence-based audit of GPT-5.5 \method{} memory.}
Automated judgments cover 5,523 entries; 16 volunteers evaluated
500 sampled memories. Factual and Evidence are evaluator scores that
report Yes percentages, including No and Uncertain in the denominator.
Revision is a corpus-level ground-truth statistic computed from memory
history, shared by the two evaluator rows; it is not a rater score or
an error rate. The gray column marks this different quantity.}
\label{tab:memory-reliability}
\centering
\renewcommand{\arraystretch}{1.22}
\setlength{\tabcolsep}{3pt}
\small
\begin{tabular*}{\textwidth}{@{\extracolsep{\fill}}llcc>{\columncolor{ComateSky}}c@{}}
\toprule
\textbf{Subset} & \textbf{Evaluator} &
\textbf{Factual score (\%)} & \textbf{Evidence score (\%)} &
\textbf{Revision (GT corpus \%)} \\
\midrule
\multirow{2}{*}{\textbf{All-25}} & GPT-5.6 Terra & 89.9 & 81.9 & \\
& Human & 95.6 & 90.2 & \multirow{-2}{*}{20.4} \\
\cmidrule{1-4}
\multirow{2}{*}{\textbf{Hard-12}} & GPT-5.6 Terra & 85.8 & 76.5 & \\
& Human & 92.4 & 84.8 & \multirow{-2}{*}{18.1} \\
\bottomrule
\end{tabular*}
\end{table}

An automated audit of all 5,523 entries by GPT-5.6 Terra, a different
model from the GPT-5.5 backbone that wrote them, and human evaluation of
500 sampled entries judge factual support and citation entailment
(Table~\ref{tab:memory-reliability}, Appendix~\ref{app:memory-evaluation}).
Yes rates are 89.9\% and 81.9\% for the audit and 95.6\% and 90.2\% for
humans, with No and Uncertain judgments kept in the denominator.
These assessments complement task outcomes by examining whether
stored claims are supported and adequately cited, rather than
assuming that successful gameplay implies reliable memory.

\section{Conclusion}
\label{sec:conclusion}

\method{} organizes parallel agents' experience into evidence-grounded
collective memory with explicit epistemic status and applicability
conditions. The method operates on the same level-wise branching,
state-handoff, and retry scaffold as the no-consolidation baseline.
Under this shared protocol on the public ARC-AGI-3 games, six GPT-5.5
agents reach 80.1 RHAE,
complete 171 levels, and clear 22 games; nine agents reach 80.9 RHAE
and 173 levels.
GPT-5.6 Sol reaches 97.0 RHAE with
25 game clears and 183 completed levels.
The standard six-agent configuration adds 29 levels and nine game clears
over the shared-scaffold baseline. Action and total-token comparisons
account for memory-related model calls, while direct memory
audits distinguish factual support from the sufficiency of citations.
We demonstrate these gains on ARC-AGI-3 and believe that the
consolidation mechanism may inform broader long-horizon interactive
exploration.

\clearpage
\subsection*{AI use statement}

We used GitHub Copilot and Claude Code as writing assistance tools to improve the clarity, conciseness, and grammatical correctness of the text, including proofreading for typographical errors, rephrasing complex sentences for readability, and ensuring consistent terminology throughout the paper. Claude Code was also used to search for related work; the authors verified the resulting text.

\subsection*{Ethics statement}

The human memory audit (Appendix~\ref{app:memory-evaluation}) involved
16 volunteers recruited through the authors' personal networks, who acted
as annotators of model-generated memory entries about ARC-AGI-3 game
mechanics. Participation was voluntary and unpaid, and participants were
informed of the task and of how their judgments would be used. The
evaluated material contains no personal or sensitive content, and no
personally identifiable information about the participants was collected.

\subsection*{Reproducibility statement}

Section~\ref{sec:method} describes the consolidation executor, observer-view
trajectories, segmented processing, and retrieval.
Section~\ref{sec:experiments} specifies the common search scaffold,
budgets, comparison conditions, and complete difficult-game subsets.
The appendix gives the sources of the official reference scores,
reviews related work, and details memory evaluation.
Interaction traces, memory artifacts, frozen prompts, key configurations,
source code, and scoring scripts are released to
support reproduction.

\bibliography{references}
\bibliographystyle{iclr2027_conference}

\clearpage
\appendix
\section{Official Reference Scores}
\label{app:official-scores}

The reference scores in Section~\ref{sec:introduction} are ARC Prize's
own evaluations on the same 25 public games with its standard
single-agent harness. They count every action of first-contact play,
so they indicate how difficult the games remain under direct play
rather than serving as a baseline under our protocol.

For GPT-5.5 at high reasoning effort, the ARC Prize scorecard released
on 2026-05-01 reports 0.73\% RHAE, completing 5 of 183 levels and no
game with 4,409 actions in total \citep{arcprize2026gpt55scorecard}.
ARC Prize's analysis post links this scorecard as its public-demo
replays; the 0.43\% quoted in the post is measured on the semi-private
set \citep{arcprize2026gpt55analysis}. For GPT-5.6 Sol, the ARC Prize
results page reports 13.33\% on the public set at max reasoning effort
and 7.78\% on the semi-private set \citep{arcprize2026gpt56sol}.
Because our runs use high effort, we also compute the high-effort
public score from the per-game results on that page, which gives
about 5.2\%. We quote public-set scores because our experiments use
the public games; semi-private scores are measured on different games.

\section{Detailed Comparison with Related Memory Methods}
\label{app:related}

\paragraph{Memory from an agent's own experience.}
Reflexion stores verbal self-reflections across repeated trials of the
same task and keeps only the most recent ones; an evaluator scores the
task outcome, but the reflections themselves are not checked
\citep{shinn2023reflexion}. ExpeL extracts general insights by comparing
successful and failed trials, and a separate extraction model up- or
down-votes existing insights, removing those whose count reaches zero
\citep{zhao2023expel}. A-MEM stores each interaction as a note and lets
an LLM link and rewrite notes over time \citep{xu2025amem}, and CDMem
summarizes past trials into context-indexed guidance \citep{gao2025cdmem}.
In these methods, an insight is kept according to outcome signals, votes,
or the memory model itself, and derived insights do not cite the specific
steps that support them.

\paragraph{Memory across trajectories, agents, and tasks.}
ReasoningBank distills free-text memory items from trajectories that an
LLM judges successful or failed, and its parallel test-time scaling
contrasts several sampled trajectories for the same query
\citep{ouyang2026reasoningbank}. ACE maintains itemized context entries
with helpful and harmful counters, written by reflector and curator roles
from execution feedback and de-duplicated by embedding similarity
\citep{zhang2026ace}. G-Memory organizes multi-agent collaboration
trajectories across tasks and links each insight to the queries it came
from \citep{zhang2025gmemory}; Agent KB distills experience from different
agent frameworks into a shared knowledge base curated by an LLM ranker and
a utility score \citep{tang2025agentkb}; and Collaborative Memory tags
fragments shared among users and agents with provenance used for access
control \citep{rezazadeh2025collaborative}. None of these checks a stored
claim against the observations behind it, and conflicting entries are
merged, replaced, or left unaddressed rather than kept unresolved.

\paragraph{The base harness.}
The Symbolica framework that our harness extends gives its orchestrator
and subagents one shared memory store, asks writers to separate confirmed
findings from hypotheses in free text, and answers queries with an LLM
instructed to return only what the memories support
\citep{symbolica2026arcgentica}. No step checks an entry against the game
trajectory, so the writer decides what counts as confirmed. The individual
memory condition in Table~\ref{tab:memory-sharing} shares these native
memories, with their writer-assigned labels, across the six agents, and
therefore tests self-labeled sharing directly: it reaches 51.0 RHAE,
below the 55.1 of B6.

\paragraph{What \method{} adds.}
\method{} assigns this decision to a separate consolidator. It reads the
agents' notes together with observer-view trajectories, checks each claim
against the recorded actions and outcomes, attaches the supporting records
as evidence, keeps conflicting findings unresolved or restricts their
scope, and records the conditions under which a finding held
(Section~\ref{sec:memory}). Outcome-based filtering cannot make this
decision during exploration. A level can be passed on a partly wrong or
incomplete interpretation, while an agent that fails may still have
observed a correct mechanism, as in the LS20 example of
Section~\ref{sec:introduction}. Whether a claim is established therefore
depends on the observations behind it rather than on the outcome of the
attempt that produced it. Because each claim carries its evidence, later
observations can revise it, and its support can be audited directly
(Section~\ref{sec:memory-reliability}).

\section{Memory Evaluation}
\label{app:memory-evaluation}

We assess the GPT-5.5 \method{} memory corpus using two questions
with different evidence packets. The automated audit covers all
5,523 memory entries, using a fresh GPT-5.6 Terra context and a single
question for each judgment; the evaluator differs from the GPT-5.5
backbone that wrote the entries. The human audit covers 500 sampled memory
entries evaluated by 16 volunteers from diverse occupational backgrounds
recruited through the authors' personal networks.

\paragraph{Factual correctness.}
The rater receives the complete finding, its citations, visible
before/after frames, and additional recorded interactions from the
same relevant exploration phase. Additional material is selected by
a fixed rule, with at most 300 action-index records and four extra
transitions. The question is whether the complete claim holds within
its stated scope and conditions, not whether a plausible fragment
can be supported. A visible contradiction receives No; conditions
not covered by the material or uninterpretable evidence receive Uncertain.

\paragraph{Evidence entailment.}
The rater receives the finding and the interaction records referenced
by its own citations, without the extra material used for the factual
question. Yes requires support for the subject, trigger, conditions,
effect, and stated limitations. Partial support, mismatched references,
or overgeneralization receive No; missing or unreadable cited material
receives Uncertain. A finding can be correct while its citations are
insufficient, so these judgments are kept separate.

\paragraph{Reporting.}
For both questions, the Yes percentage retains No and Uncertain
judgments in the denominator. The human sample comprises 500 memory
entries, not merely 500 rating events. A non-Yes judgment is therefore
not automatically a factual error. Table~\ref{tab:memory-reliability}
reports All-25 and the complete Hard-12 subset separately; the human
Hard-12 subset comprises 250 of the 500 sampled entries.
The sampled human assessment complements the full-corpus automated
audit; it is not presented as a paired measure of rater agreement.

\paragraph{Revision history.}
The reported revision percentages are 20.4\% overall and 18.1\% on
Hard-12. These describe memory maintenance, not a rater judgment or
factual-error rate: revisions can refine evidence, scope, or epistemic
status without reversing a finding. The audit thus distinguishes the
validity of claims, the sufficiency of their citations, and changes
to the stored record.

\end{document}